%% file: main.tex
\documentclass[11pt]{article}

\PassOptionsToPackage{table}{xcolor}

\usepackage[final]{acl}

\usepackage{times}
\usepackage{latexsym}
\usepackage[T1]{fontenc}
\usepackage[utf8]{inputenc}
\usepackage{microtype}
\usepackage{inconsolata}

\usepackage{amsmath}
\usepackage{amssymb}
\usepackage{amsthm}
\usepackage{graphicx}
\usepackage{booktabs}
\usepackage{multirow}
\usepackage{array}
\usepackage{algorithm}
\usepackage{algorithmic}

\definecolor{resnapOrange}{HTML}{C97348}
\definecolor{resnapOrangeDark}{HTML}{8B4220}
\definecolor{resnapOrangeBg}{HTML}{FDF5F0}
\definecolor{resnapBlue}{HTML}{4B7AA6}
\definecolor{resnapBlueDark}{HTML}{254A6E}
\definecolor{resnapBlueBg}{HTML}{EEF5FC}
\definecolor{resnapGreen}{HTML}{418B75}
\definecolor{resnapGreenDark}{HTML}{1F5C4A}
\definecolor{resnapGreenBg}{HTML}{EAF5F0}
\definecolor{resnapPurple}{HTML}{7B6CA8}
\definecolor{resnapSlate}{HTML}{637387}

\title{When to Resize, When to Prune? Training-Free Visual Token\\Compression via Rate-Distortion Routing and On-Manifold Selection}

\author{Rui Peng \\
  School of Cyber Science and Engineering, Wuhan University \\
  Wuhan 430072, China \\
  \texttt{ruip0729@whu.edu.cn}}
\hypersetup{pdfauthor={Rui Peng}}

\begin{document}
\maketitle

\input{sections/00_abstract}
\input{sections/01_intro}
\input{sections/02_motivation}
\input{sections/03_method}
\input{sections/04_experiments}
\input{sections/05_analysis}
\input{sections/06_related}
\input{sections/07_conclusion}

\bibliography{references}

\end{document}

%% file: sections/00_abstract.tex
\begin{abstract}
Dynamic-resolution vision-language models (VLMs) preserve fine detail through thousands of 2D rotary visual tokens, incurring quadratic vision-encoding and prefill costs. Yet recent audits expose a \emph{resizing paradox}: at matched token budgets, simple pixel resizing often outperforms training-free pruners and mergers on dense scenes, while failing on tight-budget charts and ultra-high-resolution visual search. We trace this paradox to two coupled failures: \emph{allocation blindness}, where static pruning punches out-of-distribution holes in dense images while resizing blurs tiny targets, and \emph{off-manifold compression}, where merging and naive selection distort token geometry or waste slots on blank canvas. We present \textbf{ReSnap}, a training-free, zero-threshold framework pairing \textbf{RD-Router}---which balances cross-scale resize distortion against spatially calibrated effective rank to route each image across pure resizing, pre-scaling, or full-resolution pruning---with \textbf{ManifoldSnap}, which snaps uncentered foreground weights strictly onto intact tokens via lightweight Voronoi-medoid quantization. Across full benchmarks on Qwen3.5-9B and Qwen3-VL-4B, ReSnap beats resizing and prior methods at every budget while accelerating 4K serving with shorter reasoning traces.
\end{abstract}

%% file: sections/01_intro.tex
\section{Introduction}
\label{sec:intro}

\begin{figure}[t]
\centering
\includegraphics[width=\linewidth]{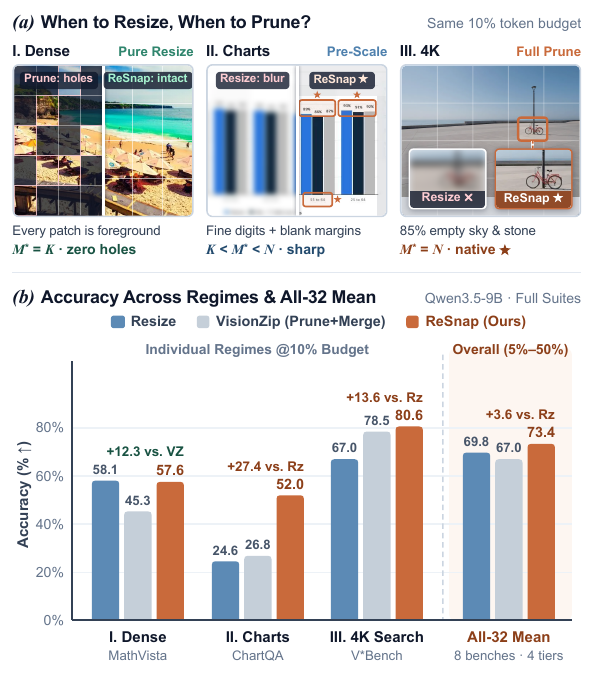}
\caption{\textbf{When to resize, when to prune.} (a)~At 10\% budget, pruning punches holes in dense scenes~(I) while resizing blurs fine digits~(II) and 4K targets~(III); ReSnap adapts across all three regimes. (b)~Multi-suite trade-off on Qwen3.5-9B.}
\label{fig:teaser}
\end{figure}

\begin{figure*}[t]
\centering
\includegraphics[width=0.95\linewidth]{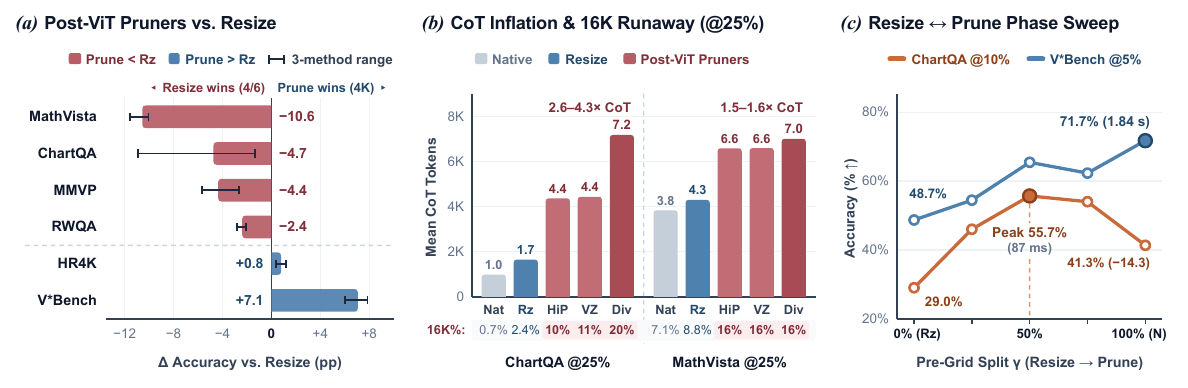}
\caption{\textbf{Why post-ViT pruning underperforms pixel resizing.} (a)~Accuracy gap vs.\ Resize on Qwen3.5-9B: pruners lose on dense scenes and win only on 4K search. (b)~At 25\% budget, OOD holes inflate CoT length and 16K loops. (c)~No static pre-scaling ratio $\gamma$ fits all tasks.}
\label{fig:diagnosis}
\end{figure*}

Dynamic-resolution vision-language models (VLMs), such as Qwen3-VL \citep{bai2025qwen3vl} and Qwen3.5 \citep{yang2026qwen35}, preserve aspect ratios and fine visual detail by encoding images into thousands of tokens indexed by 2D multimodal rotary position embeddings (M-RoPE; \citealp{su2024roformer}). Because vision encoding and language prefill scale quadratically with token count, training-free compression has focused on token merging \citep{bolya2023tome,yang2025visionzip}, saliency and diversity pruning \citep{alvar2025divprune,liu2026hiprune,liu2026pace}, and optimal-transport selection \citep{chen2026otprune,cho2026floc}. Yet recent audits (\textsc{ResizeBench}, \citealp{borse2027resizebench}; \textsc{VTC-Bench}, \citealp{liao2026vtcbench}) expose a striking \emph{resizing paradox}: at matched token budgets, plain pixel resizing beats every post-ViT pruner and merger across general benchmarks on Qwen3.5-9B (Tables~\ref{tab:main_q35} and~\ref{tab:resize_vs_resnap}), while collapsing on high-resolution search tasks (Figure~\ref{fig:teaser}a).

We trace this paradox to two coupled failures. First, existing compressors suffer from \emph{allocation blindness}, pushing every image through a single static pipeline. Because dynamic-resolution VLMs train on continuous resized scales with intact 2D grids, resizing dense scenes stays strictly in-distribution with zero holes. Post-ViT pruning instead punches out-of-distribution (OOD) holes through foreground at full ViT cost, destabilizing downstream reasoning and inflating chain-of-thought length until naive pruning becomes both slower and less accurate. Conversely, resizing wide-margin charts or 4K scenes blurs small targets past recognition, whereas encoding an intermediate pre-scaled grid and discarding blank canvas keeps fine details sharp. Second, even when selection is required, standard compressors suffer from \emph{off-manifold distortion and canvas waste}: merging blurs distinct glyphs and scrambles rotary phases, while centering \citep{wen2026cenprune}, uniform weighting \citep{chen2026otprune}, sinks, and greedy selection waste slots on blank canvas.

We resolve both failures with \textbf{ReSnap} (\emph{Resolution-Routed On-Manifold Snapping}), a training-free, zero-threshold framework requiring no auxiliary networks and a single compressed LLM pass (Figure~\ref{fig:overview}). ReSnap couples two geometric modules: \emph{RD-Router} determines how much to resize versus prune per image by balancing cross-scale resize loss against spatially calibrated effective rank, routing smoothly across pure resizing, pre-scaling, and full-resolution pruning with aligned M-RoPE offsets; \emph{ManifoldSnap} determines which tokens to keep when pruning is needed, snapping uncentered foreground weights onto intact tokens via fast Voronoi-medoid quantization. Completing all compression upstream of the decoder preserves FlashAttention-2, multi-turn prefix KV caching, and visual KV reduction, while a single-pass variant, \emph{ReSnap-Fast}, replaces the dual-view probe with a closed-form pre-grid for latency-critical 4K serving.

In summary, our contributions are threefold. First, we diagnose the resizing paradox through OOD 2D holes, reasoning-trace inflation, and three geometric flaws (Section~\ref{sec:motivation}). Second, we introduce zero-threshold ReSnap and single-pass ReSnap-Fast, running completely upstream without auxiliary networks (Section~\ref{sec:method}). Third, across full official benchmarks on Qwen3.5-9B and Qwen3-VL-4B, ReSnap sweeps all eight core Qwen3.5 suites (73.39\% mean, +3.25~pp over Resize across nine suites), transfers unchanged to Qwen3-VL-4B (68.28\% across nine suites, +3.93~pp over Resize), and delivers $2.40\times$ cold-cache 4K serving speedup with the shortest generated reasoning traces (Sections~\ref{sec:experiments}--\ref{sec:analysis}).

%% file: sections/02_motivation.tex
\section{Diagnosing the Resizing Paradox}
\label{sec:motivation}

A frozen vision encoder and spatial merger map an image to $N$ native visual tokens, each carrying a feature vector and a 2D grid position. Compressing $N$ tokens down to a budget $K$ naturally factorizes into pre-encoder \emph{resizing} to an intermediate grid of $M$ tokens followed by post-encoder \emph{selection} down to $K$. On full-benchmark Qwen3.5-9B (Table~\ref{tab:main_q35}, Figure~\ref{fig:diagnosis}a), post-ViT pruners trail pure resizing across general benchmarks while offering minimal 4K serving speedup.

\begin{figure*}[t]
\centering
\includegraphics[width=0.94\linewidth]{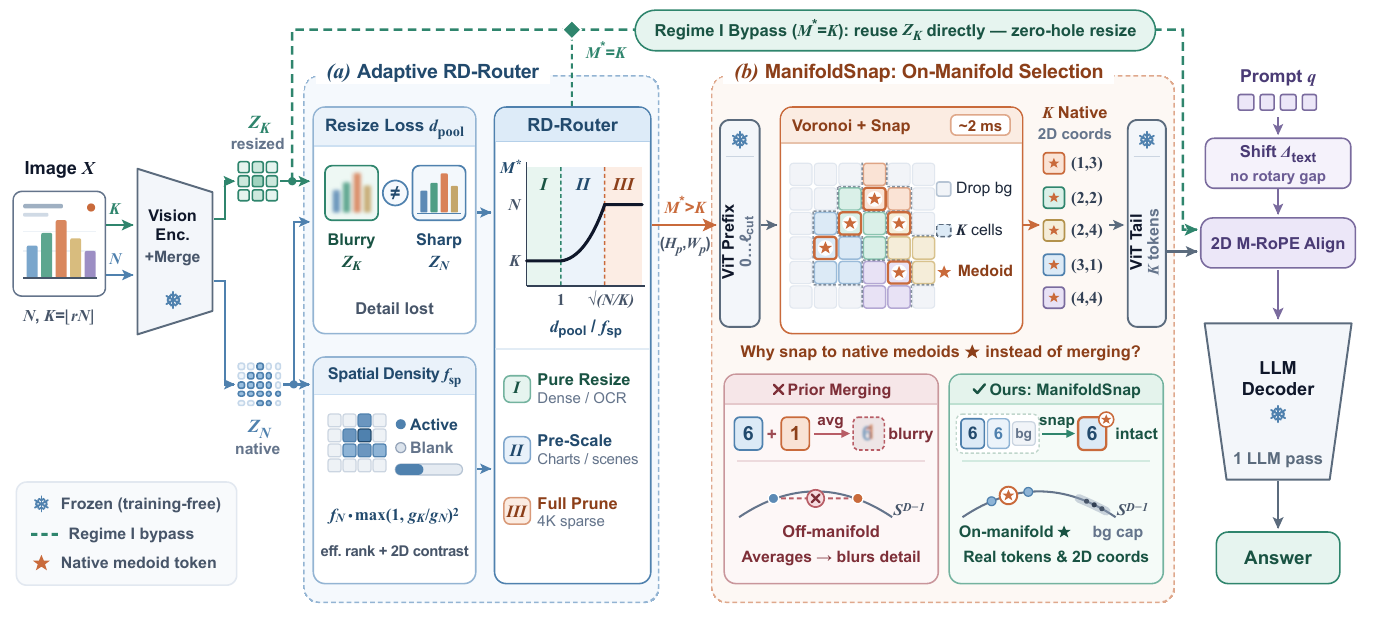}
\caption{\textbf{Overview of ReSnap.} (a)~RD-Router balances resize distortion against spatially calibrated density to route each image across pure resizing, pre-scaling, or full pruning. (b)~ManifoldSnap snaps foreground tokens onto intact medoids with aligned 2D M-RoPE positions.}
\label{fig:overview}
\end{figure*}

\paragraph{Failure 1: Allocation blindness and CoT inflation.}
Dynamic-resolution VLMs \citep{yang2026qwen35} train on continuous resized scales with intact 2D grids, so resizing compact, information-dense images keeps M-RoPE topology strictly in-distribution. Post-ViT pruning instead punches OOD holes through foreground regions, causing sharp accuracy drops on dense reasoning benchmarks and fracturing fine text \citep{liu2026provenance}. Worse, these broken grids destabilize downstream generation (Figure~\ref{fig:diagnosis}b): pruned inputs inflate chain-of-thought length up to $4.3\times$ on ChartQA \citep{masry2022chartqa} and trigger far more 16K runaway loops, making naive pruning both slower and less accurate. Conversely, charts and 4K scenes surround tiny targets with vast blank canvas where resizing blurs critical details. Sweeping intermediate pre-scaling ratios $\gamma$ between pure resizing and full-resolution pruning confirms that no fixed choice works across workloads (Figure~\ref{fig:diagnosis}c): dense scenes favor pure resizing, charts peak at intermediate pre-scaling, and 4K search demands full native resolution.

\paragraph{Failure 2: Off-manifold distortion and canvas waste.}
Even when selection from a larger grid is needed, three geometric flaws undermine post-ViT selectors. First, \emph{off-manifold merging} averages distinct glyphs or object parts, pulling representations inside the unit sphere where classification margins collapse and rotary phases interfere destructively. Second, \emph{centered-sphere blow-up} arises when per-token mean-centering precedes spherical normalization \citep{wen2026cenprune}: its Jacobian diverges near the background mean, scattering tiny background ripples across the entire sphere so blank patches mimic diverse tokens, whereas uncentered normalization confines blank canvas to one tight spherical cap. Third, \emph{canvas slot waste} occurs when uniform weights \citep{chen2026otprune}, attention sinks \citep{darcet2024registers}, or greedy facility location surrender foreground slots whenever aggregate background mass dominates. Together, these failures call for adaptive per-image resolution routing paired with uncentered foreground selection on intact tokens.

%% file: sections/03_method.tex
\section{Method: ReSnap}
\label{sec:method}

Figure~\ref{fig:overview} illustrates ReSnap. Given an image with $N$ native visual tokens and a target budget $K$, RD-Router chooses an image-specific pre-encoding size $M^*$ between them without thresholds, and ManifoldSnap selects $K$ intact tokens whenever the pre-grid exceeds the budget. All compression finishes upstream of the LLM, preserving FlashAttention-2 \citep{dao2024flashattention2} and multi-turn KV caching \citep{zheng2024sglang}.

\subsection{RD-Router: Adaptive Rate-Distortion Routing}
\label{sec:rd_router}

RD-Router balances resizing distortion against pruning risk using two dimensionless statistics in projector space. First, encoding the image at the resized target grid and at native resolution produces unit-normalized token views. For each target cell $c$, let $\hat{z}_c$ denote the resized token and $\bar{z}_c$ the unit-normalized average of native tokens pooled into that cell; their mean cosine drift measures resize distortion:
\begin{equation}
\label{eq:dpool}
d_{\mathrm{pool}} = \frac{1}{K} \sum_{c=1}^{K} \bigl(1 - \hat{z}_c^\top \bar{z}_c\bigr)_+.
\end{equation}
Small values indicate that resizing preserves visual semantics, whereas large values signal blurred digits or tiny high-resolution targets.

Second, we quantify visual density by calibrating feature effective rank with 2D spatial boundary contrast. We compute the normalized Roy--Vetterli effective rank $f_N$ \citep{roy2007effective} from the centered native feature Gram matrix. Because effective rank ignores 2D spatial arrangement, structured layouts with repeated cells can appear low-rank even when every spatial boundary carries information. Reusing the same two views (zero extra ViT passes, zero hyperparameters), we compute the mean four-neighbor cosine contrast along adjacent grid edges at the resized and native scales, denoted $g_K$ and $g_N$. Because their ratio measures 1D boundary packing per axis under downsampling, squaring it yields our 2D areal density calibration:
\begin{equation}
\label{eq:fsp}
f_{\mathrm{sp}} = f_N \cdot \max\!\left(1,\, \frac{g_K}{g_N}\right)^2.
\end{equation}
On sparse 4K scenes dominated by uniform background, local contrast remains nearly scale-invariant so spatial density stays close to effective rank, permitting aggressive pruning; on dense tables, charts, or compact images, downsampling packs distinct adjacent cells together, inflating density to protect intact 2D grids via resizing.

Expanding the pre-encoder grid reduces spatial aliasing inversely with linear scale while increasing selection entropy logarithmically with grid size. Writing $x=\log(M/K)$, the 2D rate-distortion objective is $2d_{\mathrm{pool}} e^{-x/2}+f_{\mathrm{sp}}x$. Minimizing it over $0\leq x\leq\log(N/K)$ gives the pre-grid size:
\begin{equation}
\label{eq:rd_law}
M^* = \operatorname{clip}\!\left(K \left(\frac{d_{\mathrm{pool}}}{f_{\mathrm{sp}}}\right)^2,\; K,\; N\right).
\end{equation}
Without any thresholds, Eq.~\eqref{eq:rd_law} separates three operating regimes: \emph{Pure Resize}, returning the intact resized grid with zero holes; \emph{Pre-Scale + Prune}, encoding an aspect-preserving intermediate grid before selection; and \emph{Full-Res Prune}, retaining native resolution for tiny targets. Whenever pre-scaling shrinks the visual grid, we shift all post-image text indices accordingly to close the rotary gap and ensure exact parity with resizing in the pure-resize regime. For latency-critical single-turn 4K serving, single-pass ReSnap-Fast replaces the dual-view probe with a closed-form pre-grid balancing downsampling and pruning load.

\subsection{ManifoldSnap: On-Manifold Medoid Selection}
\label{sec:manifoldsnap}

Whenever selection is triggered, we run the vision encoder on the pre-scaled grid up to the midpoint layer (layer 13 on Qwen3.5-9B; layer 11 on Qwen3-VL-4B), retain $K$ intact tokens, and pass only those tokens through the remaining blocks. This parameter-free midpoint rule halves quadratic tail cost, avoids late-layer attention sinks, and lets deeper layers refine kept tokens. To avoid amplifying small variations near the background mean, we unit-normalize token features $\hat{z}_j$ \emph{without} mean-centering, confining blank canvas to one tight spherical cap, and compute foreground weights $w_j$ from aggregated attention--value norms \citep{fayyaz2022ats} to suppress blank margins and sinks \citep{darcet2024registers}.

Cosine distance alone merges distant duplicate digits, whereas raw spatial coordinates grow with image resolution. Pairing uncentered cosine distance with a 2D Gaussian spatial kernel of bandwidth $\sigma^2 = M^*/K$ (the average cell area; cf.\ \citealp{jiang2026car}) defines a bounded Hilbertian cost:
\begin{equation}
\label{eq:cost}
c(j, k) = 2 - \hat{z}_j^\top \hat{z}_k - \exp\!\left(-\frac{\|\mathbf{p}_j - \mathbf{p}_k\|^2}{2\sigma^2}\right).
\end{equation}
Locally, Eq.~\eqref{eq:cost} deduplicates neighboring patches on one object, while across separated digits the spatial kernel vanishes to preserve duplicates.

Finally, we select an intact subset $S$ of $K$ tokens minimizing weighted 2-Wasserstein quantization risk. Unlike Token Pooling \citep{marin2023tokenpooling}, which outputs off-manifold averages, ManifoldSnap initializes $S$ with the $K$ highest-weight foreground peaks to avoid allocating slots to blank regions. It then alternates Voronoi partitioning with discrete medoid snapping until convergence:
\begin{equation}
\label{eq:medoid}
\begin{aligned}
\mathcal{V}_k &= \bigl\{j : k = \arg\min_{s \in S} c(j, s)\bigr\}, \\
k &\leftarrow \arg\min_{m \in \mathcal{V}_k} \sum_{j \in \mathcal{V}_k} w_j\, c(j, m).
\end{aligned}
\end{equation}
In our experiments, the algorithm reaches a fixed point in one to three sweeps (2.1~ms at 4K) and returns intact tokens with their 2D M-RoPE positions.

\begin{table*}[t]
\centering
\footnotesize
\setlength{\tabcolsep}{4.0pt}
\begin{tabular}{llcccccccc c}
\toprule
\textbf{Method} & \textbf{Budget} & \textbf{V*Bench} & \textbf{HR4K} & \textbf{HR8K} & \textbf{MMVP} & \textbf{MathVista} & \textbf{RWQA} & \textbf{Hallusion} & \textbf{MMMU} & \textbf{Mean} $\uparrow$ \\
\midrule
\textcolor{resnapSlate}{Native} & \textcolor{resnapSlate}{100\%} & \textcolor{resnapSlate}{90.05} & \textcolor{resnapSlate}{87.00} & \textcolor{resnapSlate}{82.50} & \textcolor{resnapSlate}{79.67} & \textcolor{resnapSlate}{82.90} & \textcolor{resnapSlate}{76.47} & \textcolor{resnapSlate}{75.08} & \textcolor{resnapSlate}{70.22} & \textcolor{resnapSlate}{80.49} \\
\midrule
VisionZip & 5\% & 66.49 & 71.62 & 68.50 & 53.33 & 38.20 & 53.46 & 48.79 & 46.00 & 55.80 \\
DivPrune & 5\% & 62.30 & 71.25 & 70.62 & 53.33 & 40.30 & 56.73 & 52.47 & 46.44 & 56.68 \\
HiPrune & 5\% & \underline{70.16} & 72.25 & 67.50 & 55.00 & 37.90 & 54.77 & 49.21 & 45.22 & 56.50 \\
OTPrune & 5\% & 52.88 & 70.50 & 67.50 & 57.00 & 39.10 & 53.20 & 51.95 & 45.44 & 54.70 \\
PACE-APC & 5\% & 68.06 & \underline{75.12} & \underline{72.12} & \textbf{60.33} & \textbf{45.80} & \underline{62.22} & \underline{59.41} & \underline{47.56} & \underline{61.33} \\
\rowcolor{resnapOrangeBg}
\textbf{ReSnap (Ours)} & 5\% & \textbf{79.06} & \textbf{79.38} & \textbf{77.12} & \underline{58.67} & \underline{45.00} & \textbf{64.84} & \textbf{65.72} & \textbf{49.56} & \textbf{64.92} \\
\midrule
VisionZip & 10\% & \underline{78.53} & \underline{81.62} & 74.00 & 59.00 & 45.30 & 63.40 & 56.68 & 50.33 & 63.61 \\
DivPrune & 10\% & 75.39 & 78.88 & 74.50 & 60.00 & 44.40 & 64.58 & 56.99 & 50.78 & 63.19 \\
HiPrune & 10\% & \underline{78.53} & 79.88 & \underline{75.00} & 54.67 & 42.30 & 64.58 & 59.52 & 49.67 & 63.02 \\
OTPrune & 10\% & 65.97 & 76.12 & 73.75 & 63.33 & 40.70 & 60.78 & 53.52 & 48.33 & 60.31 \\
PACE-APC & 10\% & 68.06 & 77.88 & 74.75 & \underline{64.33} & \underline{53.70} & \underline{68.76} & \underline{68.03} & \underline{54.00} & \underline{66.19} \\
\rowcolor{resnapOrangeBg}
\textbf{ReSnap (Ours)} & 10\% & \textbf{80.63} & \textbf{83.00} & \textbf{80.62} & \textbf{68.67} & \textbf{57.60} & \textbf{69.80} & \textbf{68.35} & \textbf{55.67} & \textbf{70.54} \\
\midrule
VisionZip & 25\% & 85.34 & 82.12 & 79.88 & 64.67 & 59.70 & \underline{73.07} & 69.30 & 56.33 & 71.30 \\
DivPrune & 25\% & \underline{86.39} & 84.12 & 80.38 & 72.00 & 56.70 & 68.10 & 65.51 & 52.22 & 70.68 \\
HiPrune & 25\% & 80.63 & 84.00 & \textbf{80.62} & 66.00 & 60.50 & 72.81 & 70.98 & 56.78 & 71.54 \\
OTPrune & 25\% & 75.92 & \underline{84.25} & 79.50 & 69.67 & 49.90 & 71.11 & 65.40 & 52.00 & 68.47 \\
PACE-APC & 25\% & 81.68 & 82.38 & 78.38 & \underline{76.67} & \textbf{75.50} & 71.76 & \underline{72.45} & \textbf{66.59} & \underline{75.68} \\
\rowcolor{resnapOrangeBg}
\textbf{ReSnap (Ours)} & 25\% & \textbf{88.48} & \textbf{86.62} & \textbf{80.62} & \textbf{78.00} & \underline{74.20} & \textbf{74.77} & \textbf{73.61} & \underline{65.33} & \textbf{77.70} \\
\midrule
VisionZip & 50\% & 84.29 & 86.00 & \textbf{82.75} & 78.33 & 74.70 & \underline{75.69} & 72.77 & 64.33 & 77.36 \\
DivPrune & 50\% & 85.34 & 85.38 & 81.00 & 78.33 & 70.50 & 73.86 & 71.61 & 59.56 & 75.70 \\
HiPrune & 50\% & \underline{87.43} & \underline{86.75} & \textbf{82.75} & 76.00 & \underline{77.20} & 74.25 & 74.45 & 66.00 & 78.10 \\
OTPrune & 50\% & 82.72 & 85.50 & \underline{82.12} & 71.00 & 65.30 & 75.16 & \underline{74.76} & 59.44 & 74.50 \\
PACE-APC & 50\% & 82.20 & 85.00 & 79.88 & \textbf{81.00} & \textbf{81.50} & \underline{75.69} & 73.82 & \underline{69.16} & \underline{78.53} \\
\rowcolor{resnapOrangeBg}
\textbf{ReSnap (Ours)} & 50\% & \textbf{90.05} & \textbf{87.00} & 81.38 & \underline{80.33} & \textbf{81.50} & \textbf{78.95} & \textbf{74.87} & \textbf{69.22} & \textbf{80.41} \\
\midrule
OTPrune & \textbf{All 32} & 69.37 & 79.09 & 75.72 & 65.25 & 48.75 & 65.06 & 61.41 & 51.30 & 64.49 \\
DivPrune & \textbf{All 32} & 77.35 & 79.91 & \underline{76.62} & 65.91 & 52.97 & 65.82 & 61.65 & 52.25 & 66.56 \\
VisionZip & \textbf{All 32} & 78.66 & 80.34 & 76.28 & 63.83 & 54.47 & 66.41 & 61.88 & 54.25 & 67.02 \\
HiPrune & \textbf{All 32} & \underline{79.19} & \underline{80.72} & 76.47 & 62.92 & 54.47 & 66.60 & 63.54 & 54.42 & 67.29 \\
PACE-APC & \textbf{All 32} & 75.00 & 80.09 & 76.28 & \underline{70.58} & \underline{64.12} & \underline{69.61} & \underline{68.43} & \underline{59.33} & \underline{70.43} \\
\rowcolor{resnapOrangeBg}
\textbf{ReSnap (Ours)} & \textbf{All 32} & \textbf{84.56} & \textbf{84.00} & \textbf{79.94} & \textbf{71.42} & \textbf{64.58} & \textbf{72.09} & \textbf{70.64} & \textbf{59.95} & \textbf{73.39} \\
\bottomrule
\end{tabular}
\caption{\textbf{Main token-compression results on Qwen3.5-9B} (8 full suites, 5\%--50\%, 5,707 items/tier; matched token budgets and a common grading protocol). ReSnap sweeps all 8/8 benchmarks (73.39\% All-32 mean, \#1 in 26/32 cells). Resize comparison is in Table~\ref{tab:resize_vs_resnap}. Best \textbf{bold}; second \underline{underlined}.}
\label{tab:main_q35}
\end{table*}

%% file: sections/04_experiments.tex
\section{Experiments}
\label{sec:experiments}

\subsection{Experimental Setup}
\label{sec:setup}

We evaluate ReSnap across four compression budgets (5\%, 10\%, 25\%, 50\%) on two distinct dynamic-resolution VLMs: Qwen3.5-9B \citep{yang2026qwen35} (27-layer pure-global ViT, 16K SGLang reasoning cap; \citealp{zheng2024sglang}) and Qwen3-VL-4B-Instruct \citep{bai2025qwen3vl} (24-layer DeepStack ViT, 8K greedy cap). Our evaluation covers nine full official benchmarks spanning ultra-high-resolution visual search, perception, math reasoning, hallucination, and college-level QA: V*Bench \citep{wu2024vstar}, HRBench-4K and HRBench-8K \citep{wang2025hrbench}, MMVP \citep{tong2024mmvp}, MathVista \citep{lu2024mathvista}, RealWorldQA \citep{xai2024realworldqa}, HallusionBench \citep{guan2024hallusionbench}, MMMU \citep{yue2024mmmu}, and stratified POPE \citep{li2023pope}. We compare against Lanczos Resize \citep{borse2027resizebench}, VisionZip \citep{yang2025visionzip}, DivPrune \citep{alvar2025divprune}, HiPrune \citep{liu2026hiprune}, PACE-APC \citep{liu2026pace}, and OTPrune \citep{chen2026otprune}. We use identical token budgets $K$ and prompts across methods. We parse multiple-choice answers deterministically and use DeepSeek~\citeyearpar{deepseek2024v3} for blind grading of open-ended responses. We measure latency on an A100.

\subsection{Main Results on Qwen3.5-9B}
\label{sec:main_results}

\begin{table*}[t]
\centering
\footnotesize
\setlength{\tabcolsep}{3.58pt}
\begin{tabular}{llccccccccc c}
\toprule
\textbf{Method} & \textbf{Budget} & \textbf{V*Bench} & \textbf{HR4K} & \textbf{HR8K} & \textbf{MMVP} & \textbf{MathV.} & \textbf{RWQA} & \textbf{Hallus.} & \textbf{MMMU} & \textbf{POPE} & \textbf{Mean} $\uparrow$ \\
\midrule
\textcolor{resnapSlate}{Native} & \textcolor{resnapSlate}{100\%} & \textcolor{resnapSlate}{81.68} & \textcolor{resnapSlate}{78.00} & \textcolor{resnapSlate}{75.50} & \textcolor{resnapSlate}{77.67} & \textcolor{resnapSlate}{70.70} & \textcolor{resnapSlate}{68.37} & \textcolor{resnapSlate}{69.19} & \textcolor{resnapSlate}{51.56} & \textcolor{resnapSlate}{90.20} & \textcolor{resnapSlate}{73.65} \\
\midrule
VisionZip & 5\% & 51.31 & 71.88 & 68.25 & 52.33 & 35.40 & 40.78 & 54.47 & 40.00 & 65.07 & 53.28 \\
DivPrune & 5\% & \underline{72.25} & 70.00 & 63.38 & 54.67 & 37.90 & \underline{54.25} & \textbf{56.57} & 39.56 & \underline{78.27} & \underline{58.54} \\
HiPrune & 5\% & 50.79 & \underline{73.75} & 68.12 & 52.33 & 34.50 & 39.08 & 53.84 & \textbf{41.11} & 65.80 & 53.26 \\
OTPrune & 5\% & 39.79 & 69.62 & 66.38 & \underline{55.67} & \underline{38.50} & 49.02 & 54.68 & \underline{40.33} & 72.07 & 54.01 \\
PACE-APC & 5\% & 67.54 & 72.12 & \underline{71.38} & 53.33 & 35.90 & 44.84 & 52.47 & 39.44 & 70.80 & 56.42 \\
\rowcolor{resnapOrangeBg}
\textbf{ReSnap (Ours)} & 5\% & \textbf{79.58} & \textbf{74.38} & \textbf{72.12} & \textbf{56.00} & \textbf{41.60} & \textbf{59.61} & \underline{54.99} & 40.11 & \textbf{81.27} & \textbf{62.18} \\
\midrule
VisionZip & 10\% & 72.77 & 77.88 & \underline{71.50} & 54.67 & 37.30 & 47.84 & 56.68 & \underline{41.22} & 76.00 & 59.54 \\
DivPrune & 10\% & \underline{80.10} & 74.25 & 70.75 & \underline{60.33} & \underline{40.10} & 56.86 & 57.41 & 39.22 & \underline{83.60} & 62.51 \\
HiPrune & 10\% & 75.39 & \textbf{78.75} & 71.12 & 53.33 & 36.10 & 47.19 & 54.78 & 41.00 & 74.87 & 59.17 \\
OTPrune & 10\% & 56.02 & 72.38 & 70.88 & 59.00 & 39.70 & 56.08 & 56.68 & 38.44 & 76.13 & 58.37 \\
PACE-APC & 10\% & 79.58 & \underline{78.12} & \textbf{72.75} & 56.33 & 38.10 & \underline{59.22} & \underline{58.57} & 40.11 & 82.20 & \underline{62.78} \\
\rowcolor{resnapOrangeBg}
\textbf{ReSnap (Ours)} & 10\% & \textbf{84.29} & 76.12 & \textbf{72.75} & \textbf{66.67} & \textbf{49.60} & \textbf{63.27} & \textbf{61.83} & \textbf{43.44} & \textbf{85.67} & \textbf{67.07} \\
\midrule
VisionZip & 25\% & 84.29 & 79.25 & \textbf{73.50} & 61.67 & 43.00 & 64.97 & 64.04 & 41.56 & 87.80 & 66.68 \\
DivPrune & 25\% & \textbf{86.39} & 78.75 & \underline{72.50} & \underline{66.33} & 47.20 & 65.36 & 62.46 & 39.22 & \textbf{89.00} & 67.47 \\
HiPrune & 25\% & 84.29 & \underline{79.88} & 70.62 & 61.00 & 41.30 & 64.84 & 61.62 & 41.44 & \underline{88.20} & 65.91 \\
OTPrune & 25\% & 72.77 & \textbf{80.25} & 72.12 & 63.00 & 44.00 & 65.36 & 60.88 & 39.78 & 81.07 & 64.36 \\
PACE-APC & 25\% & 78.53 & 77.12 & 71.50 & \textbf{71.00} & \underline{53.20} & \textbf{67.71} & \textbf{67.19} & \underline{44.11} & \underline{88.20} & \underline{68.73} \\
\rowcolor{resnapOrangeBg}
\textbf{ReSnap (Ours)} & 25\% & \underline{84.82} & 78.62 & 71.00 & \textbf{71.00} & \textbf{64.00} & \underline{67.58} & \underline{66.14} & \textbf{45.56} & \textbf{89.00} & \textbf{70.86} \\
\midrule
VisionZip & 50\% & 82.72 & \underline{79.75} & \underline{73.75} & 67.33 & 59.70 & \underline{68.37} & 68.77 & 46.22 & \underline{90.07} & 70.74 \\
DivPrune & 50\% & \underline{85.34} & 79.38 & \textbf{74.75} & 71.33 & 58.90 & 67.97 & 66.56 & 45.78 & 89.73 & 71.08 \\
HiPrune & 50\% & \textbf{86.39} & 79.50 & 71.75 & 67.33 & 59.70 & 67.58 & 68.35 & 47.67 & \textbf{90.13} & 70.93 \\
OTPrune & 50\% & 82.20 & \textbf{80.25} & 71.75 & 69.67 & 55.10 & \textbf{68.76} & 66.77 & 45.33 & 85.60 & 69.49 \\
PACE-APC & 50\% & 77.49 & 77.50 & 70.38 & \underline{77.00} & \textbf{68.00} & 67.97 & \underline{69.30} & \underline{51.56} & 88.93 & \underline{72.01} \\
\rowcolor{resnapOrangeBg}
\textbf{ReSnap (Ours)} & 50\% & 83.25 & 78.38 & 72.38 & \textbf{77.67} & \underline{66.30} & 67.06 & \textbf{69.93} & \textbf{52.33} & 89.67 & \textbf{73.00} \\
\midrule
OTPrune & \textbf{All 36} & 62.69 & 75.62 & 70.28 & 61.84 & 44.33 & 59.80 & 59.75 & 40.97 & 78.72 & 61.56 \\
HiPrune & \textbf{All 36} & 74.22 & \textbf{77.97} & 70.40 & 58.50 & 42.90 & 54.67 & 59.65 & 42.80 & 79.75 & 62.32 \\
VisionZip & \textbf{All 36} & 72.77 & \underline{77.19} & \underline{71.75} & 59.00 & 43.85 & 55.49 & 60.99 & 42.25 & 79.73 & 62.56 \\
DivPrune & \textbf{All 36} & \underline{81.02} & 75.59 & 70.34 & 63.16 & 46.02 & \underline{61.11} & 60.75 & 40.95 & \underline{85.15} & 64.90 \\
PACE-APC & \textbf{All 36} & 75.78 & 76.22 & 71.50 & \underline{64.41} & \underline{48.80} & 59.93 & \underline{61.88} & \underline{43.80} & 82.53 & \underline{64.99} \\
\rowcolor{resnapOrangeBg}
\textbf{ReSnap (Ours)} & \textbf{All 36} & \textbf{82.98} & 76.88 & \textbf{72.06} & \textbf{67.84} & \textbf{55.38} & \textbf{64.38} & \textbf{63.22} & \textbf{45.36} & \textbf{86.40} & \textbf{68.28} \\
\bottomrule
\end{tabular}
\caption{\textbf{Cross-architecture transfer on Qwen3-VL-4B-Instruct} (all 9 full suites, 5\%--50\%, 7,207 items/tier; midpoint layer 11). ReSnap leads all 4/4 tiers (68.28\% All-36 mean, +3.29~pp vs.\ PACE-APC, +3.93~pp vs.\ Resize 64.35\%) and wins 8/9 suites. Best \textbf{bold}; second \underline{underlined}.}
\label{tab:q3vl4b_summary}
\end{table*}

Tables~\ref{tab:main_q35} and~\ref{tab:resize_vs_resnap} confirm the resizing paradox at full benchmark scale. Pure Lanczos Resize outperforms every post-ViT pruner and merger across general benchmarks because intact grids prevent severe collapses on MathVista, HallusionBench, and MMMU, yet resizing degrades steeply on high-resolution search benchmarks where tiny targets are blurred away. ReSnap resolves this trade-off across every budget tier (Table~\ref{tab:main_q35}): it reaches the highest All-32 mean at 73.39\% (+2.96~pp over PACE-APC and over +6~pp above post-ViT pruners), sweeps all eight benchmarks overall, ranks first in 26 of 32 cells, and virtually matches uncompressed Native performance at 50\% budget.

Directly comparing against pixel resizing across all nine suites (Table~\ref{tab:resize_vs_resnap}), ReSnap wins eight of nine benchmarks with an overall lead of +3.25~pp (74.50\% vs.\ 71.25\%). Its largest gains arise on high-resolution search (V*Bench, HRBench-4K, HRBench-8K) and real-world perception (RealWorldQA, MMVP), matching resizing on MMMU.

\subsection{Cross-Architecture Transfer on Qwen3-VL-4B}
\label{sec:transfer}

Transferring the exact same zero-threshold operator and unified midpoint rule (layer 11, avoiding the late attention sink) to Qwen3-VL-4B-Instruct confirms strong generalization across all nine suites (Table~\ref{tab:q3vl4b_summary}). ReSnap leads every budget tier, wins eight of nine benchmarks overall, and reaches a 68.28\% All-36 mean---outperforming PACE-APC by +3.29~pp, DivPrune by +3.38~pp, and Resize by +3.93~pp. The margins are widest at 5\% and 10\% budgets, where ReSnap preserves fine details on V*Bench (surpassing Native) while preventing collapse on MathVista and HallusionBench.

%% file: sections/05_analysis.tex
\section{Analysis}
\label{sec:analysis}

\begin{figure*}[t]
\centering
\includegraphics[width=0.97\linewidth]{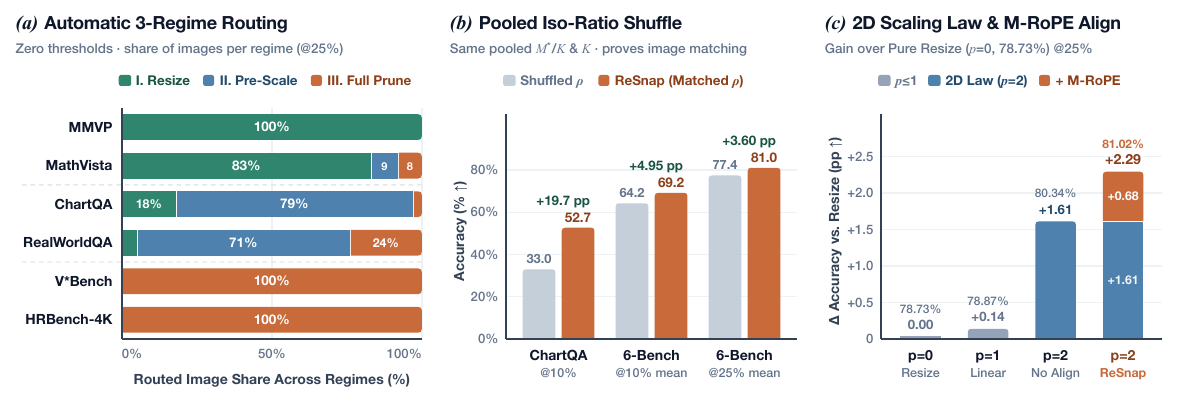}
\caption{\textbf{Emergent routing and causal verification (Qwen3.5-9B).} (a)~Three-regime share at 25\% budget. (b)~Pooled Iso-Ratio shuffle (3,004 queries, matched pre-scale ratios). (c)~Quadratic 2D scaling and M-RoPE alignment gain over Resize at 25\% budget.}
\label{fig:routing_causal}
\end{figure*}

\subsection{Causal Verification of RD-Router}
\label{sec:causal}

Without any thresholds or dataset priors, Eq.~\eqref{eq:rd_law} separates images cleanly across all three regimes (Figure~\ref{fig:routing_causal}a): compact dense benchmarks route predominantly to pure resizing, charts transition smoothly from intermediate pre-scaling at tight budgets to resizing at higher budgets, and 4K visual search routes almost entirely to full-resolution pruning. To verify that accuracy gains stem from \emph{per-image matching} rather than a larger average pre-scale budget, we pool all images across benchmarks and randomly permute their pre-scaling ratios while holding ManifoldSnap, M-RoPE alignment, per-query budgets, and pooled compute strictly fixed (Figure~\ref{fig:routing_causal}b). Matched routing beats the shuffled control by +4.28~pp over 3,004 queries---winning with \emph{strictly less} ViT compute on dense scenes, confirming that over-expanding compact images hurts while starving 4K blurs fine targets.

\begin{table}[t]
\centering
\footnotesize
\setlength{\tabcolsep}{3.8pt}
\begin{tabular}{l ccc}
\toprule
\textbf{Benchmark} & \textbf{Resize} & \textbf{ReSnap (Ours)} & \textbf{$\Delta$} \\
\midrule
V*Bench & 71.33 & \textbf{84.56} & \textcolor{resnapGreenDark}{\textbf{+13.23}} \\
HRBench-4K & 79.53 & \textbf{84.00} & \textcolor{resnapGreenDark}{\textbf{+4.47}} \\
HRBench-8K & 74.81 & \textbf{79.94} & \textcolor{resnapGreenDark}{\textbf{+5.13}} \\
MMVP & 68.58 & \textbf{71.42} & \textcolor{resnapGreenDark}{\textbf{+2.84}} \\
MathVista & 64.53 & \textbf{64.58} & \textcolor{resnapGreenDark}{\textbf{+0.05}} \\
RealWorldQA & 68.66 & \textbf{72.09} & \textcolor{resnapGreenDark}{\textbf{+3.43}} \\
HallusionBench & 70.53 & \textbf{70.64} & \textcolor{resnapGreenDark}{\textbf{+0.11}} \\
MMMU & \textbf{60.08} & 59.95 & $-$0.13 \\
POPE-1,500 & 83.18 & \textbf{83.33} & \textcolor{resnapGreenDark}{\textbf{+0.15}} \\
\midrule
\rowcolor{resnapOrangeBg}
\textbf{All-9 Mean} & 71.25 & \textbf{74.50} & \textcolor{resnapGreenDark}{\textbf{+3.25}} \\
\bottomrule
\end{tabular}
\caption{\textbf{ReSnap vs.\ Lanczos Resize on Qwen3.5-9B} (4-tier means, 5\%--50\%, all 9 suites). ReSnap wins 8/9 benchmarks (+3.25~pp overall).}
\label{tab:resize_vs_resnap}
\end{table}

We further validate the routing geometry at 25\% budget (Figure~\ref{fig:routing_causal}c). Varying the routing exponent shows that linear scaling barely improves over pure resizing, whereas our 2D quadratic law yields a clear +2.14~pp jump across five of six suites. Removing M-RoPE text alignment degrades performance, especially on pre-scaled images where rotary gaps widen most.

\subsection{Geometric Ablations of ManifoldSnap}
\label{sec:ablations}

\begin{figure*}[t]
\centering
\includegraphics[width=\linewidth]{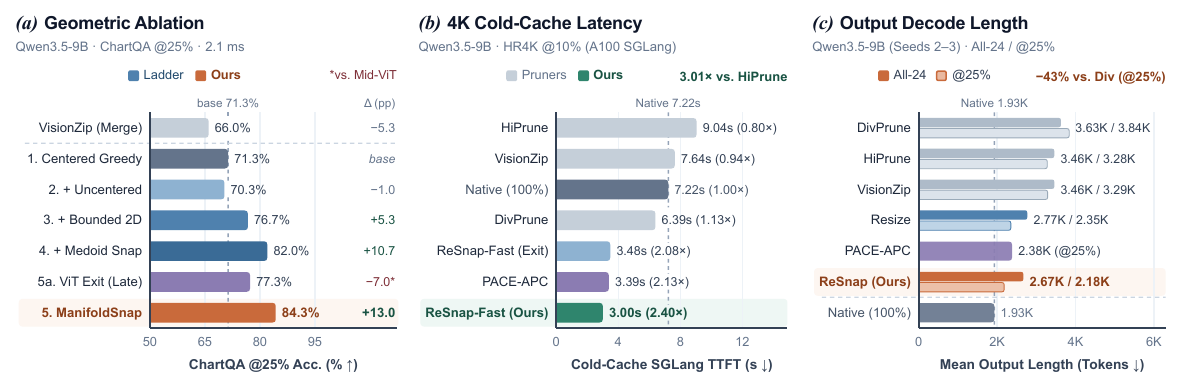}
\caption{\textbf{ManifoldSnap ablations, 4K cold-cache latency, and decode length (Qwen3.5-9B).} (a)~ChartQA@25\% ablation ladder. (b)~A100 SGLang cold-cache TTFT on HR4K@10\%. (c)~Mean output length across benchmarks (Seeds 2--3).}
\label{fig:ablation_hw}
\end{figure*}

Figure~\ref{fig:ablation_hw}a isolates each ManifoldSnap component on Qwen3.5-9B ChartQA@25\%. Off-manifold VisionZip merging stalls well below centered greedy selection because averaged glyphs shrink inside the unit sphere. Removing mean-centering alone slightly lowers accuracy because greedy selection can still allocate slots to blank regions. The bounded 2D spatial cost keeps distant copies of the same digit separate, and initializing medoids at foreground peaks reduces the slots spent on blank regions. Full ManifoldSnap improves accuracy by 13.0~pp over centered greedy selection and runs $7\times$ faster (2.1~ms at 4K). Cutting at the ViT midpoint also outperforms ViT-exit selection by +7.0~pp while halving tail vision compute: it acts before late attention sinks form and lets deeper blocks refine kept tokens across both pure-global and DeepStack encoders.

\subsection{4K Hardware Efficiency and Trade-Offs}
\label{sec:efficiency}

In uncontended A100-80GB SGLang serving (Figure~\ref{fig:ablation_hw}b), post-ViT pruners still execute every vision block at full 4K resolution and yield little to no cold-cache TTFT speedup over Native. Pairing closed-form pre-scaling with midpoint cutting, single-pass ReSnap-Fast achieves $2.40\times$ cold-cache TTFT speedup on HRBench-4K@10\% ($3.01\times$ vs.\ HiPrune). Because all visual compression finishes upstream without materializing decoder attention weights, both modes preserve FlashAttention-2, CUDA graphs, linear visual KV savings, and multi-turn SGLang RadixAttention prefix reuse.

\begin{table}[t]
\centering
\footnotesize
\setlength{\tabcolsep}{4.0pt}
\begin{tabular}{l ccc c}
\toprule
\textbf{Method (Qwen3.5-9B)} & \textbf{10\%} & \textbf{25\%} & \textbf{50\%} & \textbf{Mean} $\uparrow$ \\
\midrule
\textcolor{resnapSlate}{Native (100\%)} & \textcolor{resnapSlate}{\textemdash} & \textcolor{resnapSlate}{\textemdash} & \textcolor{resnapSlate}{\textemdash} & \textcolor{resnapSlate}{85.98} \\
\midrule
DivPrune & 59.38 & 70.83 & 79.02 & 69.74 \\
HiPrune & 58.85 & 72.60 & 81.93 & 71.13 \\
VisionZip & 60.26 & 72.58 & 81.98 & 71.61 \\
\textcolor{resnapSlate}{Resize (lossy)} & \textcolor{resnapSlate}{60.80} & \textcolor{resnapSlate}{78.06} & \textcolor{resnapSlate}{82.85} & \textcolor{resnapSlate}{73.90} \\
\midrule
\rowcolor{resnapGreenBg}
\textbf{ReSnap-Fast (1-Pass)} & \underline{67.91} & \underline{78.99} & \underline{83.36} & \underline{76.76} \\
\rowcolor{resnapOrangeBg}
\textbf{ReSnap (RD-Router)} & \textbf{69.27} & \textbf{81.02} & \textbf{84.36} & \textbf{78.22} \\
\bottomrule
\end{tabular}
\caption{\textbf{ReSnap-Fast vs.\ ReSnap on Qwen3.5-9B} (10\%--50\% stratified means). For the corresponding 4K latency at 10\% budget, see Figure~\ref{fig:ablation_hw}b.}
\label{tab:q35_fast_cmp}
\end{table}

Table~\ref{tab:q35_fast_cmp} summarizes the accuracy--latency trade-off between both modes. Single-pass ReSnap-Fast already beats Resize and all post-ViT pruners for latency-critical 4K serving, while adaptive ReSnap adds +1.46~pp by keeping intact grids on dense inputs. Equally important for reasoning VLMs, Figure~\ref{fig:ablation_hw}c shows that ReSnap generates the shortest reasoning traces across benchmarks, reversing the CoT inflation and runaway loops triggered by OOD holes in post-ViT pruners.

%% file: sections/06_related.tex
\section{Related Work}
\label{sec:related}

\paragraph{Resizing paradox and pre-scaling.}
Dynamic-resolution VLMs \citep{yang2026qwen35} encode arbitrary grids with 2D M-RoPE \citep{su2024roformer}. \textsc{VTC-Bench} \citep{liao2026vtcbench} and \textsc{ResizeBench} \citep{borse2027resizebench} showed pixel resizing beats pruners on dense VQA yet fails on fine targets. Prior works study fixed pre-scaling (MMTok; \citealp{dong2026mmtok}), spectral resizing/pruning (ResVision, \citealp{zhan2026resvision}; Omni-Prune, \citealp{zhong2026omniprune}), or trained OCR compressors \citep{huang2026carry}. Closest, PACE \citep{liu2026pace} condenses via block-0 contrast before Layer-2 pruning; ReSnap routes strictly upstream via a zero-threshold 2D law coupling resize drift and spatially calibrated effective rank \citep{roy2007effective}.

\paragraph{Merging, pooling, and upstream selection.}
Token mergers average visual patches \citep{bolya2023tome,kim2024tofu,shang2025prumerge,yang2025visionzip,xie2026sadtm,gong2025cubistmerge,zhou2026calibrated}, and Token Pooling \citep{marin2023tokenpooling} emits off-manifold averages that blur glyphs and perturb rotary positions. Upstream selectors \citep{fayyaz2022ats,alvar2025divprune,wen2025dart,liu2026hiprune,lou2026geoprune,baek2026agilepruner,wen2026cenprune,chen2026otprune,cho2026floc} preserve intact tokens but typically assume fixed grids or centered/uniform costs, while CAR \citep{jiang2026car} uses a multiplicative RBF kernel with decoder reallocation rather than a bounded upstream metric with intact 2D M-RoPE provenance \citep{liu2026provenance}.

\paragraph{Serving-compatible acceleration.}
In-LLM pruners \citep{chen2024fastv,zhang2025sparsevlm,xing2025pyramiddrop,li2026migpruner} and KV compressors \citep{lu2026hierkv,ma2026efficiency} drop visual states inside decoder layers, often requiring attention materialization or breaking multi-turn prefix reuse \citep{zheng2024sglang}. Completing routing and midpoint selection upstream leaves the decoder unmodified and preserves FlashAttention-2 and RadixAttention.

%% file: sections/07_conclusion.tex
\section{Conclusion}
\label{sec:conclusion}

We traced the dynamic-resolution resizing paradox to static token allocation and off-manifold compression, resolving both with ReSnap. Pairing zero-threshold rate-distortion routing with fast on-manifold medoid snapping, ReSnap outperforms pixel resizing and prior compressors on Qwen3.5-9B (73.39\% across eight suites) and Qwen3-VL-4B (68.28\% across nine suites) with the shortest reasoning traces, while single-pass ReSnap-Fast delivers $2.40\times$ cold-cache 4K speedup. More broadly, effective visual token compression must jointly respect intact 2D grid topology and discrete token geometry; extending adaptive rate-distortion routing to multi-image streams and video understanding is a promising avenue for future work.